%% file: main_arxiv.tex
\documentclass{article} %

\usepackage[utf8]{inputenc}
\usepackage[T1]{fontenc}
\usepackage{amsmath,amssymb,amsthm,mathtools,bm}
\usepackage{booktabs,array,multirow,graphicx,xcolor,enumitem}
\usepackage{tikz}
\usetikzlibrary{positioning,arrows.meta,calc,shapes.geometric,fit,backgrounds}
\usepackage{url}
\usepackage[colorlinks=true,linkcolor=blue!50!black,citecolor=blue!50!black,urlcolor=blue!50!black]{hyperref}
\usepackage{microtype}

\usepackage[preprint]{icml2026} %
\icmltitlerunning{SOLAR: Neural Operator Training with Solver Online Labeling and Replay}

\newcommand*{\setmacro}[2]{\expandafter\gdef\csname M@#1\endcsname{#2}}
\newcommand*{\M}[1]{\ifcsname M@#1\endcsname\csname M@#1\endcsname\else\textbf{?}\fi}
\IfFileExists{gen/macros.tex}{\input{gen/macros.tex}}{}
\IfFileExists{gen/solar_macros.tex}{\input{gen/solar_macros.tex}}{}
\newcommand*{\gen}[1]{\IfFileExists{gen/#1.tex}{\input{gen/#1.tex}}{\par\noindent\fbox{\textbf{pending: \detokenize{#1}}}\par}}
\newcommand*{\fig}[3]{\IfFileExists{fig/#1}{\includegraphics[width=#2\linewidth]{fig/#1}}{\fbox{\parbox{#2\linewidth}{\centering pending figure: #3}}}}

\newtheorem{theorem}{Theorem}

\newcommand{\R}{\mathbb{R}}
\newcommand{\norm}[1]{\left\lVert #1\right\rVert}

\newcommand{\Nth}{\mathcal{N}_\theta}
\newcommand{\Sol}{\mathcal{S}}
\newcommand{\dt}{\Delta t}
\renewcommand{\algorithmicrequire}{\textbf{Input:}}
\renewcommand{\algorithmicensure}{\textbf{Output:}}

\begin{document}

\twocolumn[
\icmltitle{SOLAR: Neural Operator Training with Solver Online Labeling And Replay}

\icmlsetsymbol{equal}{*}
\begin{icmlauthorlist}
  \icmlauthor{\'Atila Ambr\'osio Luna}{puc}
  \icmlauthor{Ulisses Braga-Neto}{tamuece}
  \icmlauthor{Maziar Raissi}{ucr}
  \icmlauthor{Eduardo Gildin}{tamupe}
\end{icmlauthorlist}
\icmlaffiliation{puc}{Department of Mathematics, Pontif\'icia Universidade Cat\'olica do Rio de Janeiro, Rio de Janeiro, Brazil}
\icmlaffiliation{tamuece}{Department of Electrical and Computer Engineering, Texas A\&M University, College Station, TX, USA}
\icmlaffiliation{ucr}{Department of Mathematics, University of California, Riverside, Riverside, CA, USA}
\icmlaffiliation{tamupe}{Department of Petroleum Engineering, Texas A\&M University, College Station, TX, USA}
\icmlcorrespondingauthor{\'Atila Ambr\'osio Luna}{lacucaratila@aluno.puc-rio.br}
\icmlkeywords{neural operators, solver-in-the-loop, replay, PDE surrogates, Fourier neural operator}
\vskip 0.3in
]

\printAffiliationsAndNotice{}
\providecommand{\Ex}{\mathbb{E}}
\providecommand{\Jon}{\ell}
\providecommand{\Joff}{J_{\mathrm{sup}}}
\providecommand{\eapp}{\varepsilon_{\mathrm{app}}}
\begin{abstract}
We propose a novel training paradigm for neural operators where the learning targets are provided by a classical PDE solver applied on the neural operator outputs themselves. Training with {\em solver online labeling} (SOL) changes the traditional logic of applying the classical solver offline, storing its rollouts, and then training the neural operator on those. The methodology can be applied in principle to any neural operator and classical solver. By training the neural network on outputs of the solver on the network outputs, the neural operator becomes a fast surrogate of the classical solver during inference-time rollouts. %
Inspired by imitation learning with replay, \emph{SOLAR} (Solver Online Labeling And Replay) achieves higher training efficiency by storing a limited number of previous pairs of inputs and outputs and not querying the solver at every step. A theoretical analysis shows that the rollout error of an autoregressive neural operator is bounded by its solver residual on its own states and that a SOLAR-trained neural operator that fits the archive drives the residual to the approximation error of the network class. On seven one-dimensional PDE benchmarks, SOLAR-FNO (Fourier Neural Operator with SOLAR training) is more accurate than SOL-FNO without replay on 12 of 14 equation--grid pairs while using one quarter of the solver evaluations, reproduces the Cahn--Hilliard solver to $0.2\,\%$ where SOL-FNO and a conventionally trained FNO stay at the error of the identity map, and, without any offline dataset, is as accurate as a conventionally trained FNO on half of the pairs where the latter learns; on two-dimensional Navier--Stokes it reaches a lower error than the conventionally trained FNO in less training time.

\end{abstract}

\section{Introduction}\label{sec:intro}
Many problems in science and engineering require repeated simulation of time-dependent partial differential equations (PDEs): design optimization, uncertainty quantification, control and inverse problems typically require solving a PDE thousands of times with different parameters or boundary conditions. 
\emph{Neural operators}, such as the Fourier Neural Operator (FNO)~\citep{li2021fno}, DeepONet~\citep{lu2021} and their variants~\citep{kovachki2023neuraloperator}, amortize this cost by learning the PDE solution operator offline and provide fast surrogates at inference time. %

Neural operators are typically trained by first having a solver generate a large number of trajectories, storing them, and using that as the training data. This needs the solver in bulk \emph{before} training, for a sufficiently dense sampling of possible parameter and boundary condition configurations, which leads to significant computation and storage costs. In addition, the neural network is trained on the solver rollouts, but at inference the network feeds on its \emph{own} predictions, so small errors lead it to states never seen in training, a distribution shift that has motivated noise injection and multi-step objectives~\citep{brandstetter2022mp,sanchez2020gns,lippe2023pderefiner}.

A new approach that circumvents these difficulties is the {\em solver online labeling} (SOL) paradigm, which was initially proposed for Physics-Informed Neural Networks~\citep{makki2026newpinns}. An early version of SOL training for neural operators was the SOL-DeepONet algorithm presented in~\cite{luna2026soldeeponet}. In the SOL paradigm, the network is trained against the action of a conventional solver on its own outputs. The discrepancy between the network prediction and the solver-evolved state is minimized (a ``pull--push'' interaction), and boundary conditions and numerical stability are delegated to the solver.

In this paper, we propose \emph{SOLAR} (Solver Online Labeling And Replay) training for neural operators. Like SOL, it applies to any neural operator architecture and classical time-stepping solver. Also similarly to SOL, it trains the network on the solver applied to the network's own outputs, which allows the trained neural operators to reproduce the solver behavior at inference time when facing new states not seen during training. However, in SOL, every solver evaluation yields one training pair that is used for a single gradient step and discarded, while SOLAR stores training pairs in a limited archive and takes its optimizer steps on minibatches drawn from the archive, so that the solver is queried only every $k_\ell$ iteration and every pair is reused about $k_\ell$ times (here, we use $k_\ell=4$). A \emph{start buffer} of the network's own predicted states lets the labelled rollouts start anywhere on the evaluation horizon.  The mechanism is akin to imitation learning with replay, where a policy is learned by querying the expert on the learner's own states and aggregating the labeled states~\citep{ross2011dagger}. 

Our contributions are summarized below:
\begin{enumerate}[leftmargin=*,itemsep=1pt,topsep=2pt]
  \item A novel neural operator training paradigm called \mbox{SOLAR} (Solver Online Labeling And Replay) for time-evolution PDEs, which employs a classical solver as the training signal and does not require an offline dataset (Section~\ref{sec:method}).
  \item A theoretical analysis (Section~\ref{sec:theory}) showing that the rollout error of an autoregressive neural operator, whatever its architecture, is bounded by its solver residual on its own states and that a SOLAR-
trained neural operator that fits the archive drives
the residual to the approximation error of the network class.
  \item A comprehensive experimental evaluation applying a SOLAR-trained Fourier Neural Operator (SOLAR-FNO) to classical benchmarks (Burgers, advection, Allen--Cahn, Fisher--KPP, Korteweg--de~Vries, Kuramoto--Sivashinsky, Cahn--Hilliard, and Navier--Stokes)
  comparing the baseline SOL training without replay, SOLAR training with and without the start buffer, and conventional training, with regards to prediction error, training time and number of solver evaluations (Section~\ref{sec:SOLAR}), with zero-shot super-resolution and out-of-prior tests.
\end{enumerate}

\section{Related Work}\label{sec:related}
\paragraph{Neural operators.} Fourier~\citep{li2021fno}, DeepONet~\citep{lu2021}, Wavelet~\citep{tripura2023wno}, Galerkin-attention~\citep{cao2021galerkin} and adaptive Fourier~\citep{guibas2022afno} neural operators are trained on offline data; physics-informed variants~\citep{li2021pino} add a PDE residual term. 

\paragraph{Residual and solver-based training.} Differentiable-solver training ~\citep{um2020solver} 
require differentiating through the solver; in SOLAR, the solver is a non-differentiated black-box oracle. NewPINNs~\citep{makki2026newpinns} replace the residual loss in PINNs by solver consistency; it also covers steady-state and inverse problems. SOL-DeepONet was introduced in \cite{luna2026soldeeponet} as an early solver online labeling training method for neural operators. 

\paragraph{Rollout error accumulation and \mbox{replay.}} Rolling out a time-stepper on its own predictions makes errors compound, and remedies include perturbed inputs, unrolled training and iterative refinement~\citep{brandstetter2022mp,sanchez2020gns,lippe2023pderefiner,stachenfeld2022coarse}. 
DAgger, an imitation learning scheme, queries the expert on the learner's own states and aggregates the labelled states into a growing dataset~\citep{ross2011dagger}. A theoretical analysis of the DAgger scheme bounds the error of the iterates on their own states by how well the aggregated data are fit. Replay buffers are key components in reinforcement learning to improve data efficiency~\cite{fedus2020revisiting}. SOLAR applies these ideas to neural operator training with solver online labeling and replay. %

\section{ SOLAR: SOL Training with Replay}\label{sec:method}
\paragraph{Setting.}\label{sec:fno-method}
Consider an autonomous time-evolution PDE:
  \begin{equation}
  \frac{\partial u(x,t)}{\partial t}  \,=\, {\cal F}(u(x,t))\,,
  \end{equation}
where $u(\cdot,t)$ is assumed to be in an appropriate function space
${\cal X}$, and ${\cal F}:{\cal X} \rightarrow {\cal X}$ is a spatial  differential operator. For a well-posed PDE, the {\bf flow map operator}
  $\Phi_t: {\cal X} \rightarrow {\cal X}$ advances the solution $u_0$ at the initial time $t=0$ to time $t$: $\Phi_t(u(\cdot,0)) \,=\, u(\cdot,t)$.
Since the PDE is autonomous, given a small $\dt > 0$, $\Phi_{\dt}(u(x,t)) \,=\, u(x,t+\dt)$
advances the solution by $\dt$ given any $t$.
 The goal of solver online labeling training is to
  learn the $\dt$-flow operator using a classical solver acting on the neural network own
  outputs. 

\paragraph{Training Objective.}
 Let the PDE be semi-discretized at $N$ points and consider a classical solver $\Sol:\R^N\to\R^N$ that advances a state by $\dt$ while handling any boundary conditions. 
At inference time, the network is applied autoregressively, $\hat u_{k+1}=\Nth(\hat u_k)$, replacing the solver. Hence, we want to train a network $\Nth:\R^N\to\R^N$ such that $\Nth(u_k)\approx\Sol(u_k)$. 
The solver output is treated as a constant: back-propagation passes only through the one-step prediction $\Nth(u_k)$, not through $\Sol$ and not through the previous steps of the rollout. Hence, $\Sol$ may be any black-box solver, and because it is applied on the network's own predictions, the network learns to reproduce its behavior when it is rolled out at inference time.

\paragraph{Scaled increment option.} %
\label{sec:resid}
 We propose two schemes to predict the next state, either directly or by its increment with respect to the current state. Which one is used depends on the relative one-step change $r=\norm{\Sol(u)-u}/\norm{u}$ on states seen during training. 
When $r$ is small, a direct prediction of $u_{k+1}$ must reproduce $u_k$ to a precision below $r$ before it learns anything about the increment, so we let
\begin{equation}\label{eq:residual}
 \Nth(u)=u+\Delta t \times s_{\mathrm{out}} \times \tilde{\Nth}\!\big(u/s_{\mathrm{in}}\big),
\end{equation}
whenever $r$ is below 1\%, where $\tilde{\Nth}$ is the original neural operator, and the scaling coefficients $s_{\mathrm{in}}$ and $s_{\mathrm{out}}$ are the root-mean-square values of $u$ and of the increment rate $(\Sol(u)-u)/\Delta t$, rounded to one digit. Among our benchmark PDEs, this is the case for KdV and Kuramoto--Sivashinsky ($r\approx0.2\,\%$ per macro step at $N=16$, against $2$ to $26\,\%$ for Burgers, advection, Allen--Cahn and Fisher--KPP) and for Cahn--Hilliard once its phases have separated.

\paragraph{SOL training with replay.}\label{sec:archive}
In the baseline SOL training loop, every solver evaluation yields one pair $(u_k,y_k)$ that enters a single gradient step and is then discarded. 
By contrast, SOLAR training keeps the last $A$ pairs (in our experiments, $A = 32,768$) in a first-in-first-out (FIFO) archive $\mathcal{A}$. A training iteration takes its optimizer steps on $R$ minibatches of size $b$ drawn uniformly from $\mathcal{A}$. The rollout with solver queries, i.e., the \emph{labelling rollout}, is performed only every $k_\ell$-th iteration (in our experiments, we use $k_\ell = 4$), at which point an initial state is drawn randomly from a start pool $\mathcal{P}=\{u_0^{(j)}\sim\mu\}_{j=1}^{P}$, the solver is run {\em on the network own outputs} on a rollout of length $K$, and the results are pushed into $\mathcal{A}$. No weight updates occur during labeling rollouts.  

\begin{algorithm}[t]
\caption{SOLAR: solver online labeling and replay training}\label{alg:SOLAR}
\begin{algorithmic}[1]
\REQUIRE solver $\Sol$, network $\Nth$, prior $\mu$, initial state pool size $P$, batch $B$, rollout length $K$, training iterations $I$; archive capacity $A$, labelling period $k_\ell$, replay steps $R$, replay batch size $b$; horizon T; start buffer probability $p$.
\STATE Draw initial state pool $\mathcal{P}=\{u_0^{(j)}\sim\mu\}_{j=1}^{P}$;\quad  $\mathcal{A}\gets\emptyset$ (FIFO, capacity $A$);\quad $\mathcal{B}\gets\emptyset$ (FIFO)
\FOR{$i=1,\dots,I$}
  \IF[labelling rollout]{$i\bmod k_\ell=0$}
    \STATE Sample an initial state $u_0$ from $\mathcal{P}$ with probability $1-p$ or from $\mathcal{B}$ with probability $p$, with time index $t$, if $\mathcal{B}$ contains at least 256 states.
    \FOR{$k=0,\dots,K-1$}
      \STATE $y_k\gets\Sol(u_k)$;\ push $(u_k,y_k)$ into $\mathcal{A}$;  
      \STATE $u_{k+1}\gets\Nth(u_k)$ \COMMENT{predicted state, not a solver output}
      \STATE push $(u_{k+1},\,t+k+1)$ into $\mathcal{B}$ if $t+k+1<T$ 
    \ENDFOR
  \ENDIF
  \FOR[training with replay: optimizer steps on stored pairs in the archive]{$r=1,\dots,R$}
    \STATE Draw a sample $\{(u^{(j)},y^{(j)})\}_{j=1}^b$ from $\mathcal{A}$;
    \STATE $\theta\gets$ AdamW step on $\sum_{j=1}^b\norm{\Nth(u^{(j)})-y^{(j)}}_2^2$
  \ENDFOR
\ENDFOR
\end{algorithmic}
\end{algorithm}

\paragraph{Start buffer.}\label{sec:buffer}
A small modification to the previous scheme is necessary, because if the labelling rollouts all start from initial states ($t=0$) and run for $K$ steps, the solver is never queried on states deeper than $K$ steps into a trajectory, whereas the evaluation runs for $T>K$ steps. For some PDEs, this may be detrimental. For example, in the case of Fisher--KPP the later steps are the regime in which the travelling front forms, and the solver never sees it. To remedy this, we employ a FIFO start buffer $\mathcal{B}$  of states (here, $\mathcal{B}$ holds a maximum of $4096$ states). An initial state used in a labeling rollout is drawn from the pool $\mathcal{P}$ with probability $1-p$ or from $\mathcal{B}$ with probability $p$ (here, $p=0.5$). However, only states in $\mathcal{P}$ are used until $\mathcal{B}$ holds a minimum of $256$ states. A state produced during a labelling rollout is pushed into $\mathcal{B}$ with its time index, provided that it lies before the terminal time $T$. The entire training procedure is presented in Algorithm~\ref{alg:SOLAR}.

\section{Theoretical Analysis}\label{sec:theory}

The first result we prove in this section (Theorem~\ref{SOLAR:thm:ms}) is not related directly to SOLAR training but is an existence result for autoregressive neural operators, which may be of independent interest. Roughly, it states that  ``if the residue  between the network output and the one-step solver applied on the network output is small, then the  rollout is accurate''. The second result (Theorem~\ref{SOLAR:thm:conv}) concerns SOLAR training and roughly states that ``a learner that fits the archive makes that the previous residue small''. Note that these results do not prove that stochastic gradient descent fits the archive to a given accuracy; instead, this enters as an assumption.

Let $\mathcal U\subset\R^N$ be a compact convex set of admissible states, where $N$ is the grid size (this can be guaranteed in practice by clamping the neural network and solver outputs to a maximum allowed magnitude). Let $\Sol:\mathcal U\to\mathcal U$ be the solver map and $\{\Nth\}_{\theta\in\Theta}$ the neural operator class with parameters $\theta$ and  values in $\mathcal U$.

Starting from initial state $u_0$, the empirical rollout error over a trajectory of length $K$ for a given neural operator $\Nth$ is
\begin{equation}\label{eq:jroll}
\Jon(\theta,u_0)\,=\,%
\frac1K\sum_{k=0}^{K-1}\norm{\Nth(\hat u^\theta_k)-\Sol(\hat u^\theta_k)}^2\,,
\end{equation}
where $\hat u^\theta_0=u_0$. In addition, we define the true error $e^\theta_k(\theta,u_0) =\hat u^\theta_k-u_k$ at step $k$, where $u_{k+1}=\Sol(u_k)$ is the solver rollout.
The following result relates the expected maximum true error over a trajectory of length $K$ to the expected solver rollout error in terms of the smoothness of the solver.

\begin{theorem}\label{SOLAR:thm:ms}
Under the mild assumptions that $\Sol$ is Lipschitz on $\mathcal U$ and $ \sup_{\theta\in\Theta}\sup_{u\in\mathcal{U}}\norm{\Nth(u)-\Sol(u)}^2<\infty$, there is a constant $C  > 0$ such that
\begin{equation}
\Ex_{u_0\sim\mu} \left[\max_{k=1,\ldots,K}\norm{e_k(\theta,u_0)}^2\right]\,\le\, C \,\Ex_{u_0\sim\mu}[\Jon(\theta,u_0)]\,.
\end{equation}
In particular, $\Ex_{u_0\sim\mu}[\Jon(\theta,u_0)]=0$ for a given neural\linebreak operator $\Nth$ if and only if the operator rollout reproduces the solver rollout $\mu$-almost surely.
\end{theorem}

\begin{proof}[Proof.]
Let $L_S$ be the Lipschitz constant of $\Sol$ and $\delta^\theta_k=\norm{\Nth(\hat u^\theta_k)-\Sol(\hat u^\theta_k)}$.
By the triangle inequality and the Lipschitz property of $\Sol$, the true error satisfies
\begin{equation}
\norm{e^\theta_{n+1}}\,\le\,\delta^\theta_n+L_S\norm{e^\theta_n}\,,
\end{equation}
from which it follows that $\norm{e^\theta_n}\le\sum_{j<n}L_S^{\,n-1-j}\delta^\theta_j$ by induction.
Squaring and applying the Cauchy--Schwarz inequality gives, for every $n\le K$,
\[
\begin{aligned}
\norm{e^\theta_n}^2&\,\le\,\Big(\sum_{j<n}L_S^{2(n-1-j)}\Big)\Big(\sum_{j<n}(\delta^\theta_j)^2\Big)\\
&\,\le\,K\Big(\sum_{k=0}^{K-1}L_S^{2k}\Big)\,\Jon(\theta,u_0)\,=\,C\,\Jon(\theta,u_0)\,,
\end{aligned}
\]
and taking the maximum over $n$ and expectations proves the result, with $C= K \sum_{k=0}^{K-1}L_S^{2k}$.
\end{proof}
Since $C$ grows like $L_S^{2K}$ and the Lipschitz constants of the solvers in Section~\ref{sec:experiments} exceed one (up to $4.3$ for Allen--Cahn at $N=64$), the bound is qualitative at the horizons used in the experiments: it shows that driving the residual to zero drives the rollout error to zero, not how large the rollout error is for a given residual.

Let us now consider SOLAR. Let $\theta_r$ be the neural operator parameters at the start of the labelling rollout $r$, which starts from an initial state $u_0^{(r)}\sim\mu$ drawn independently of the previous rollouts. As seen in Algorithm~\ref{alg:SOLAR}, this is followed by rounds of gradient descent that produce $\theta_{r+1}$ at the start of the next labelling rollout.
For any $\theta$, let $\hat\ell_s(\theta)$ be the loss of $\theta$ on the pairs stored by the labelling rollout $s$,
\begin{equation}
\hat\ell_s(\theta)\,=\,\frac1K\sum_{k=0}^{K-1}\norm{\Nth(\hat u^{\theta_s}_k)-\Sol(\hat u^{\theta_s}_k)}^2\,,
\label{eq:ellhat}
\end{equation}
that is, the right-hand side of~\eqref{eq:jroll} with the states $\hat u^{\theta_s}_k$ generated by $\theta_s$ from $u_0^{(s)}$ in place of the states generated by $\theta$; in particular, $\hat\ell_s(\theta_s)=\Jon(\theta_s,u_0^{(s)})$.
We say that the neural operator $\Nth$ has \emph{archive optimization error} $\gamma_r$ at parameter $\theta_r$ if
\begin{equation}
\frac1r\sum_{s=1}^r\hat\ell_s(\theta_s) -\inf_{\theta \in \Theta}\frac1r\sum_{s=1}^r\hat\ell_s(\theta) \,\le\, \gamma_r\,,
\label{eq-aoe}
\end{equation}
almost surely over the training. In the language of online learning, $\gamma_r$ is the average regret of the iterates on the sequence of losses $\hat\ell_1,\hat\ell_2,\dots$, as in the DAgger analysis~\citep{ross2011dagger}: the comparator $\theta$ is evaluated on the states visited by the iterates $\theta_s$, not on its own rollout. For a model linear in its parameters, online gradient descent on a convex surrogate of these losses has $\gamma_r=O(r^{-1/2})$~\citep{zinkevich2003online}; for a neural operator trained by stochastic gradient steps there is no such bound, and~\eqref{eq-aoe} is an assumption. We can now state the following result.

\begin{theorem}\label{SOLAR:thm:conv}
Under the same assumptions as in Theorem~\ref{SOLAR:thm:ms}, if the neural operator has archive optimization error $\gamma_r$, then for every $\eta\in(0,1]$,
\begin{equation}
\Ex_{u_0\sim\mu}\left[\frac1r\sum_{s=1}^r\Jon(\theta_s,u_0)\right]\;\le\;\eapp^2+\gamma_r+B\sqrt{\frac{2\ln(1/\eta)}{r}}\,,
\end{equation}
with probability at least $1-\eta$, where
\begin{equation}
\eapp\,=\, \inf_{\theta\in\Theta}\sup_{u\in \mathcal{U}} \norm{\Nth(u)-\Sol(u)}\,.
\end{equation}
and $B= \sup_{\theta\in\Theta}\sup_{u\in\mathcal{U}}\norm{\Nth(u)-\Sol(u)}^2<\infty$.
\end{theorem}

\begin{proof}
Let
\[
X_s\,=\,\Ex_{u_0\sim\mu}[\Jon(\theta_s,u_0)]-\Jon(\theta_s,u_0^{(s)})\,,
\]
the expectation being taken with $\theta_s$ fixed. Since $\theta_s$ depends only on the previous labelling rollouts and $u_0^{(s)}$ is drawn independently of them, the partial sums of the $X_s$ form a martingale, with increments $X_s\in[-B,B]$ by assumption.
The Azuma--Hoeffding inequality~\citep{cesabianchi2006prediction} then gives
\begin{equation}
P\left(\sum_{s=1}^r X_s\ge rt\right)\,\le\,\exp\left(-\frac{rt^2}{2B^2}\right)
\label{eq-pr1}
\end{equation}
By letting $t=B\sqrt{2\ln(1/\eta)/r}$, we obtain, with probability at least $1-\eta$,
\[ \Ex_{u_0\sim\mu}\left[\frac1r\sum_{s=1}^r\Jon(\theta_s,u_0)\right] \,\le\, \frac1r\sum_{s=1}^r \Jon(\theta_s,u_0^{(s)}) +B\sqrt{\frac{2\ln(1/\eta)}{r}} .
\]
Using~\eqref{eq-aoe}, we conclude that, almost surely, for every $\theta'\in\Theta$,
\[
\begin{aligned}
\frac1r\sum_{s=1}^r \Jon(\theta_s,u_0^{(s)})&\,=\,\frac1r\sum_{s=1}^r \hat\ell_s(\theta_s)\,\le\,\gamma_r+ \frac1r\sum_{s=1}^r\hat\ell_s(\theta')\\
& \,\le\,\gamma_r+\sup_{u \in \mathcal{U}}\norm{\mathcal N_{\theta'}(u)-\Sol(u)}^2 ,
\end{aligned}
\]
since every term of $\hat\ell_s(\theta')$ is a squared residue of $\mathcal N_{\theta'}$ at a point of $\mathcal U$. Taking the infimum over $\theta'$ and using \eqref{eq-pr1} proves the result.
\end{proof}

Theorem~\ref{SOLAR:thm:conv} says that if the archive optimization error $\gamma_r$ is small, the neural operator family is expressive (small $\eapp$), and there have been enough labeling iterations ($r$ is large) then the overall expected rollout error, and therefore the best rollout error, is small during inference.

\section{Experiments}\label{sec:experiments}
\subsection{Setup}\label{sec:setup}

\paragraph{Neural operator.}
SOLAR training is applicable to any autoregressive neural operator. In this section, we consider a Fourier neural operator FNO~\citep{li2021fno}, with width $64$, $8$ modes, four layers, $287{,}425$ parameters, whose input is the state concatenated with the grid coordinate.

\paragraph{Equations and solvers.} We consider seven one-dimensional periodic equations: Burgers ($\nu=0.01$, finite differences with RK4), linear advection (exact spectral propagator), Allen--Cahn ($\varepsilon=0.05$), Fisher--KPP ($D=0.1$, $r=1.5$), Korteweg--de~Vries, Kuramoto--Sivashinsky (all spectral RK4 with CFL sub-stepping) and Cahn--Hilliard (semi-implicit spectral). Horizons are $T=20$ to $100$ time steps. Initial states are periodic Gaussian random fields (covariance $\sigma^2(-\Delta+\tau^2)^{-\gamma}$, no mean mode; passed through a sigmoid for Fisher--KPP); the initial state pool holds $P=800$ fields and the test set $20$ independent fields. 

We also consider the 2D Navier-Stokes of~\citet{li2021fno} in vorticity form on the periodic unit square, $\partial_t w+u\cdot\nabla w=\nu\Delta w+f$ with $f=0.1\,(\sin2\pi(x+y)+\cos2\pi(x+y))$, initial vorticities from the Gaussian random field of~\citet{li2021fno}, macro step $\Delta t=1$ and $T=20$ steps, at $\nu=10^{-3}$ and $10^{-4}$. The domain is discretized into a $64\times64$ grid, and the in-loop solver is pseudo-spectral with ETDRK4, $2/3$ dealiasing and a CFL-set number of inner steps (about $20$ per macro step at $\nu=10^{-3}$, $40$ at $10^{-4}$); the test reference uses the same solver with a four times smaller CFL number on $20$ unseen initial fields. 

For Navier--Stokes, SOLAR-FNO is compared with a baseline FNO trained the usual way on data from the same solver, both with a two-dimensional FNO of $12$ modes, width $32$ and four layers, on the same GPU; every two-dimensional run is a single run and the model of the last iteration is evaluated.

\paragraph{Training.} In the one-dimensional benchmarks, the FNO is trained at $N=16$ or $N=64$ with AdamW, $B=64$, $K=9$ and $20\,000$ iterations; the checkpoint with the lowest training loss is evaluated. The SOLAR runs use the recipe of the corresponding SOL run with $k_\ell=4$, one replay step per iteration on $b=BK=576$ pairs, $A=32\,768$ and the amplitude-adaptive sub-stepping of the in-loop solver; \emph{SOLAR+buffer} adds the start buffer. The recipe was fixed before the runs and is the same for every equation. In the Navier-Stokes benchmark, SOLAR labels $32$ states every fourth iteration with the start buffer ($K=9$, $f=0.5$) and trains for $20\,000$ replay steps; the baseline trains for $200$ epochs on $1000$ trajectories ($20\,000$ pairs).

\paragraph{Baseline FNO.} The baseline FNO with standard training is matched to SOLAR-FNO by having the same solver generate $M=800$ trajectories with the same $\Delta t$, $T$ and prior, training the neural network for $500$ epochs, and keeping the epoch with the lowest training loss.

\paragraph{Metric and hardware.} For each test field the network is rolled out over the whole horizon and the relative $L_2$ error of the space--time trajectory against the solver is reported in percent, as the mean and standard deviation over the $20$ test fields of one training run; the \emph{identity baseline} $\hat u(x,t)=u_0(x)$ gives the scale. All experiments were run on a consumer-grade GPU (GTX~1650, 4\,GB); all training times are for one job on the GPU (for SOL, estimated from a short run of the same recipe, see Table~\ref{tab:solar-main}). Unless a table says otherwise, every number comes from a single training run; the standard deviations in the tables are over the test fields, not over repeated runs.

\subsection{One-Dimensional Benchmarks}\label{sec:SOLAR}
\input{gen/arxiv_table_solar_main.tex}
Table~\ref{tab:solar-main} is the main result.
\emph{Accuracy.} SOLAR without buffer reaches a lower error than SOL on \M{n_solar_lt_sol} of the $14$ equation--grid pairs and a slightly higher one on the other two (Allen--Cahn and KdV at $N=16$); with the same iteration budget it does so with one quarter of the solver evaluations, so the reuse of the pairs does not cost accuracy. On Cahn--Hilliard, where SOL and the baseline stay at the error of the identity predictor even with the same $20\,000$ iterations, SOLAR reproduces the reference solver to \M{solar_cahn_hilliard_16}\,\% at $N=16$ and \M{solar_cahn_hilliard_64}\,\% at $N=64$ (with the caveat on that solver in Section~\ref{sec:limits}). Against the matched baseline, SOLAR is at least as accurate on \M{n_solar_le_sup} of the $12$ pairs on which the baseline learns, and SOLAR+buffer on \M{n_buf_le_sup}; the baseline is more accurate than both SOLAR variants on advection at $N=64$ and on Allen--Cahn at both grids, by factors between $1.4$ and $1.7$ for SOLAR without buffer, and on Fisher--KPP at $N=64$ (\M{sup_reaction_diffusion_64} against \M{solar_reaction_diffusion_64}\,\% without and \M{buf_reaction_diffusion_64}\,\% with the buffer); on Fisher--KPP at $N=16$ it is more accurate than SOLAR without buffer (\M{sup_reaction_diffusion_16} against \M{solar_reaction_diffusion_16}\,\%), while the lower error of SOLAR+buffer in the table (\M{buf_reaction_diffusion_16}\,\%) does not persist over training seeds (mean $0.14\,\%$ over three seeds), and advection at $N=16$ is a tie.
\emph{Time.} The SOLAR runs take $4$ to $18$ minutes, against $10$ to $29$ minutes for the SOL runs of $10\,000$ or $20\,000$ iterations and $15$ to $80$ minutes for the baseline (dominated, for KdV and Kuramoto--Sivashinsky, by $500$ epochs over $80\,000$ pairs). On all $14$ pairs, which have equal budgets, SOLAR trains $1.2$ to $3.2$ times faster than SOL ($2.1$ to $3.2$ at $N=16$, $1.2$ to $1.9$ at $N=64$); the ratio of solver evaluations is exact.
\emph{Variance.} Every number of SOLAR and of the baseline in Table~\ref{tab:solar-main} is a single run. We repeated the SOLAR runs with two more seeds (network initialization, minibatches and initial-state pool): the standard deviation of the error over the three seeds is at most $0.2$ percentage points on $10$ of the $14$ pairs without buffer and on $9$ with it, and is largest on Fisher--KPP at $N=16$ without buffer ($0.7$) and on KdV and Kuramoto--Sivashinsky at $N=16$ with it ($1.0$ and $1.2$). The advantage of SOLAR+buffer over the baseline on Burgers at $N=16$ does not persist in the three-seed mean ($0.33\,\%$). The baseline was not repeated. Similarly, repeated SOL runs with different initial-state pools differ by up to about one percentage point between pools, so differences of that size between columns are not conclusive.

\begin{figure}[t]\centering\fig{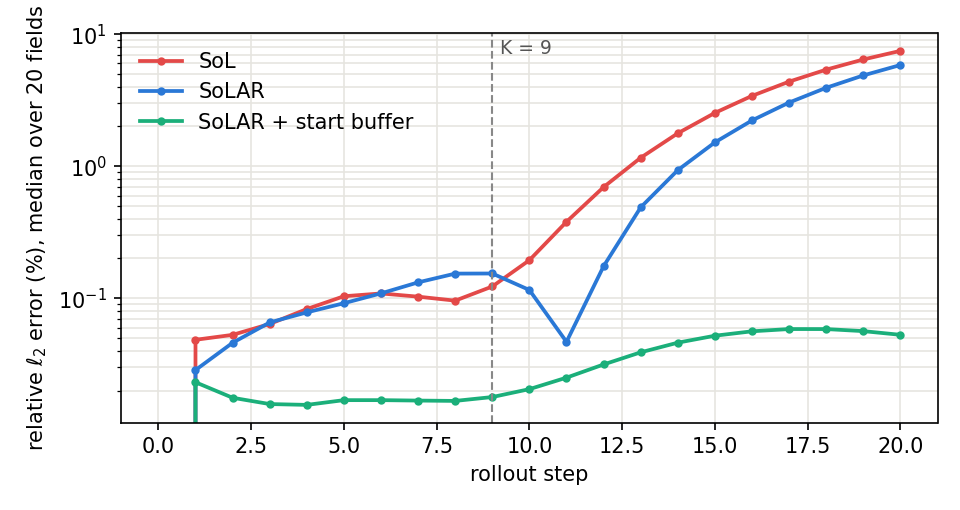}{1.0}{Fisher--KPP error per step}
\caption{Fisher--KPP, $N=16$: relative error per rollout step over the 20 test fields for SOL, SOLAR and SOLAR with the start buffer. The training rollouts of SOL and SOLAR query the solver only on steps $0$ to $K-1=8$.}\label{fig:fisher-step}
\end{figure}

\paragraph{Start buffer.} The buffer changes little on most equations (the archive already covers the first $K$ steps, and the dynamics after step $K$ resemble them) and matters where they differ. On Fisher--KPP it reduces the error from \M{fisher_fewer_16}\,\% to \M{fisher_buf_16}\,\% at $N=16$ (baseline \M{fisher_sup_16}\,\%) and from \M{fisher_fewer_64}\,\% to \M{fisher_buf_64}\,\% at $N=64$ (baseline \M{fisher_sup_64}\,\%): Figure~\ref{fig:fisher-step} shows that without the buffer the error grows sharply after step $K$, where the solver was never queried, and that with it the error stays flat over the horizon. On Kuramoto--Sivashinsky at $N=64$ it halves the error (\M{solar_ks_64} to \M{buf_ks_64}\,\%), whereas it is worse on KdV at $N=64$, possibly because predicted states after many steps are poorer starting points than the prior, and the buffer halves the number of rollouts that start from the prior. These differences hold in the means over three training seeds; the higher errors with the buffer on KdV and Kuramoto--Sivashinsky at $N=16$ and on Burgers and advection at $N=64$ in the table do not exceed the variation between seeds. The buffer fraction and $K$ were not tuned per equation.

\paragraph{Cost and solver scaling.} On all $14$ pairs SOLAR performs the same $20{,}000$ (advection: $10{,}000$) optimizer steps as SOL on one quarter of the solver evaluations, and each stored pair is used four times on average ($4.6$ with the rollout curriculum). The offline generation of the baseline still needs \M{evals_ratio_min} to \M{evals_ratio_max} times fewer solver evaluations than SOLAR; SOLAR's training time is shorter on \M{n_solar_faster_sup} of the $14$ pairs because the baseline recipe takes $500$ epochs over $16{,}000$ to $80{,}000$ stored pairs. The in-loop solvers are explicit, so their sub-steps per macro step grow like $N^{p}$ ($p=2$ for diffusion, $3$ for KdV, $4$ for the fourth-order equations) and the solver part of a run like $IBK\,N^{p+1}\log N$; archive replay divides the constant by $k_\ell$ but not the exponent. For KdV an exponential integrator (ETDRK4) treats the dispersion term exactly: its inner steps grow like $N^{\M{q_etd}}$ instead of $N^{\M{q_rk4}}$ between $N=256$ and $512$, one call at $N=512$ takes \M{ms_etd_512}\,ms instead of \M{ms_rk4_512}\,ms (\M{speedup_512}$\times$), and SOLAR trained with ETDRK4 labels at four grids reaches errors within the run-to-run variation of the RK4-label runs; the solver is at most $6\,\%$ of the training time up to $N=256$, so the integrator matters from $N=512$ upwards.

\subsection{Two-Dimensional Navier-Stokes Benchmark}\label{sec:2d}

\input{gen/arxiv_table_2d.tex}
\begin{figure*}[t]\centering\fig{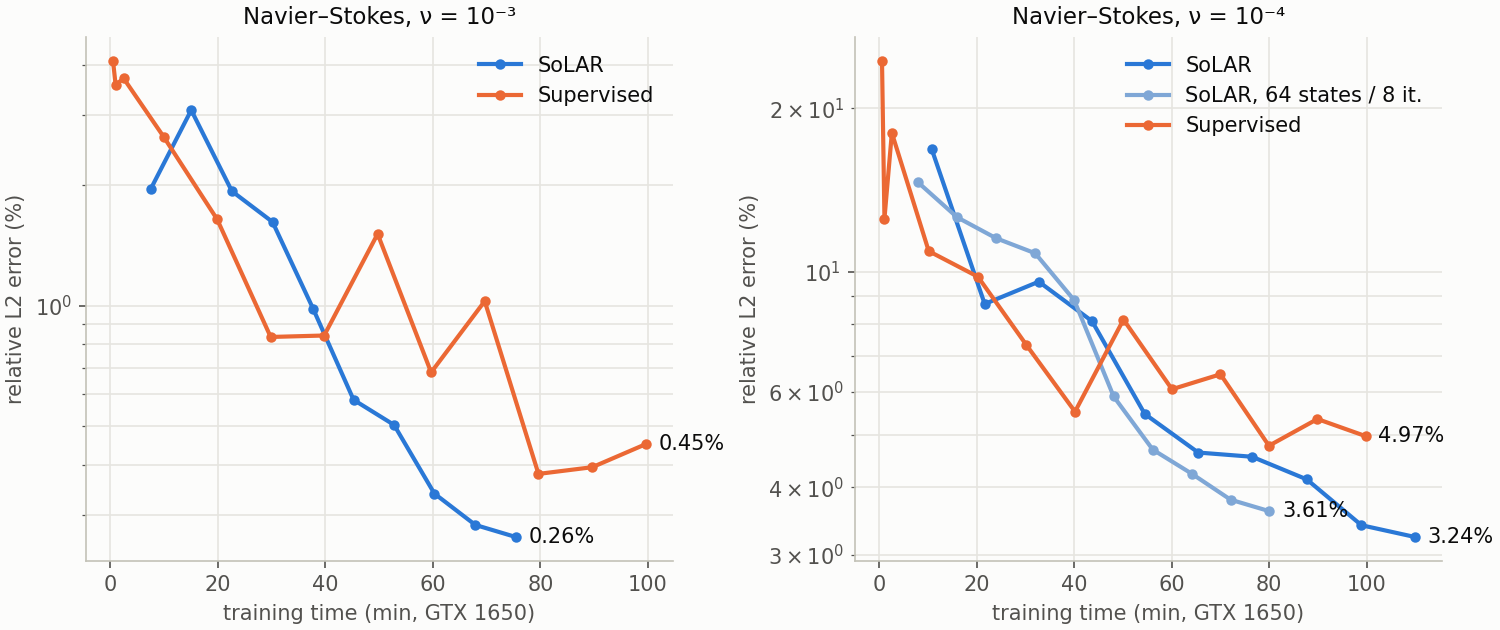}{0.8}{2D learning curves}
\caption{Relative $L_2$ test error as a function of training time on Navier--Stokes at $\nu=10^{-3}$ and $10^{-4}$ (single runs, evaluated on the current network); at $\nu=10^{-4}$ the light curve is SOLAR labelling $64$ states every $8$ iterations.}\label{fig:2d-curves}
\end{figure*}
Table~\ref{tab:2d} and Figure~\ref{fig:2d-curves} give the results. On Navier--Stokes SOLAR reaches a lower error than the baseline at both viscosities (\M{e_ns_solar_base} against \M{e_ns_sup_base}\,\% at $\nu=10^{-3}$, \M{e_ns_solar_nu1e_4} against \M{e_ns_sup_nu1e_4}\,\% at $\nu=10^{-4}$), with half the error at the last rollout step, reaches the final error of the baseline run in less training time (\M{tt_ns_solar_base} against \M{tt_ns_sup_base} minutes at $\nu=10^{-3}$; \M{tt_ns_solar_nu1e_4_b64l8} against \M{tt_ns_sup_nu1e_4} minutes at $\nu=10^{-4}$ with larger labelling batches) and uses no offline data; the advantage grows at the lower viscosity, where the error accumulates faster along the rollout. At $\nu=10^{-4}$ the solver takes more than half of the SOLAR training time; labelling $64$ states every eighth iteration (the same number of evaluations) reduces the solver time by $40\,\%$ at a small cost in error.

\subsection{Ablations and Further Tests}\label{sec:ablations}
\emph{Replay.} The SOL column of Table~\ref{tab:solar-main} is the ablation of the archive: the same recipe with every solver pair used once, i.e.\ four times more solver evaluations per optimizer step; SOLAR is more accurate on \M{n_solar_lt_sol} of the $14$ pairs and trains faster on the twelve pairs with equal budgets.
\emph{Start buffer.} The SOLAR+buffer column and Figure~\ref{fig:fisher-step} isolate the buffer: decisive for Fisher--KPP, helpful for Kuramoto--Sivashinsky at $N=64$, harmful for KdV at $N=64$, so it is reported as a separate variant.
\emph{Stabilization ingredients.} With the SOL loop at equal budget, direct prediction on Kuramoto--Sivashinsky reaches $19.5\,\%$ (identity baseline $13.9\,\%$) and the residual update~\eqref{eq:residual} $2.88\,\%$; on KdV the residual update alone is no better than the identity baseline and the input/output scaling with fp32 arithmetic brings it to $5.5\,\%$.
\emph{Zero-shot super-resolution and other initial conditions.} Applied without retraining on $256$- and $512$-point grids from the same smooth random-field modes, the SOLAR networks trained at $N=16$ stay between about $1.5$ and $5.5\,\%$ against the solver on the fine grid; on seven families of initial conditions outside the training prior the SOL networks stay below $10\,\%$ for Burgers, Allen--Cahn and Fisher--KPP and degrade on rough or localized fields for advection, KdV and Kuramoto--Sivashinsky.

\section{Limitations}\label{sec:limits}
Every SOLAR and two-dimensional number comes from a single training run (the standard deviations in the tables are over the test fields), and the SOL repetitions differ by up to about one percentage point between pools, which is the scale of many differences in Table~\ref{tab:solar-main}; the SOLAR recipe was not tuned per equation. The SOL training times except Cahn--Hilliard's are estimated from $1000$-iteration runs extrapolated to the full budget (before the start-up correction, the same estimate is within $14\,\%$ of the measured SOLAR times); with the cheap one-dimensional solvers, SOLAR's speed-up over SOL comes mostly from the cheaper iteration and its speed-up over the baseline recipe from the smaller optimizer-step budget. The semi-implicit Cahn--Hilliard reference is not converged in time at the macro step used (it errs by $20\,\%$ at $N=16$ and $9\,\%$ at $N=64$ against the same solver with $4096$ sub-steps), so the sub-percent errors of SOLAR measure agreement with the solver that produced its targets, not with the exact dynamics. Most experiments use $N=16$ or $64$, where the reference solvers of KdV, Kuramoto--Sivashinsky and Burgers are truncated models of the continuous equations. The Navier--Stokes runs use one training run per viscosity and $20$ test fields.

\section{Conclusion}\label{sec:conclusion}
Solver online labeling training lets a conventional solver, used as a gradient-free black box, define the learning target of a neural operator on the states the operator itself visits, without generating or storing a trajectory dataset. SOLAR stores every solver-labelled pair in a bounded archive and trains on replayed minibatches: on seven one-dimensional PDEs it kept or improved the accuracy of SOL on \M{n_solar_lt_sol} of $14$ equation--grid pairs with one quarter of the solver evaluations, learned the Cahn--Hilliard solver on which SOL and the baseline fail even at equal budget, and on two-dimensional Navier--Stokes reached a lower error than the baseline in less training time. The theoretical analysis helps explain why the archive does not cost accuracy: the rollout error of any autoregressive neural operator is bounded by its solver residual on its own states, without any Lipschitz assumption on the network, and a learner that fits the archive drives that residual to the approximation error of the network class.
Future work includes a DeepONet time-stepper (branch input $u_n$, no time input) trained with SOLAR, converged references for the stiff equations, inverse problems through the frozen surrogate, and a principled choice of the labelling period, archive size and buffer fraction.

\section*{Impact Statement}
This paper presents work whose goal is to advance the field of machine learning, in particular the training of neural surrogates of numerical simulators.
Cheaper training of such surrogates lowers the cost and the energy of simulation-heavy workflows in science and engineering (design optimization, uncertainty quantification, control), and removes the need to generate and store offline datasets of solver trajectories.
The main risk is over-trust: a surrogate trained in the loop with a solver remains an approximation whose error outside the training distribution is not controlled, so safety-relevant decisions should keep the numerical solver as the reference, as is done in all our evaluations.
We do not see other societal consequences of this work that must be specifically highlighted here.

\bibliography{refs}
\bibliographystyle{icml2026}

\end{document}

%% file: gen/solar_macros.tex
\setmacro{solar_reaction_diffusion_16}{2.40}
\setmacro{buf_reaction_diffusion_16}{0.04}
\setmacro{sup_reaction_diffusion_16}{0.09}
\setmacro{solar_cahn_hilliard_16}{0.17}
\setmacro{solar_reaction_diffusion_64}{1.28}
\setmacro{buf_reaction_diffusion_64}{0.34}
\setmacro{sup_reaction_diffusion_64}{0.24}
\setmacro{solar_ks_64}{1.72}
\setmacro{buf_ks_64}{0.86}
\setmacro{solar_cahn_hilliard_64}{0.19}
\setmacro{n_solar_le_sup}{6}
\setmacro{n_buf_le_sup}{6}
\setmacro{n_solar_lt_sol}{12}
\setmacro{n_solar_faster_sup}{11}
\setmacro{evals_ratio_min}{36}
\setmacro{evals_ratio_max}{180}
\setmacro{fisher_fewer_16}{2.40}
\setmacro{fisher_buf_16}{0.04}
\setmacro{fisher_sup_16}{0.09}
\setmacro{fisher_fewer_64}{1.28}
\setmacro{fisher_buf_64}{0.34}
\setmacro{fisher_sup_64}{0.24}
\setmacro{ms_rk4_512}{16.9}
\setmacro{ms_etd_512}{9.8}
\setmacro{q_rk4}{2.88}
\setmacro{q_etd}{1.00}
\setmacro{speedup_512}{1.7}
\setmacro{e_ns_sup_base}{0.45}
\setmacro{tt_ns_sup_base}{80}
\setmacro{e_ns_solar_base}{0.26}
\setmacro{tt_ns_solar_base}{60}
\setmacro{e_ns_sup_nu1e_4}{4.97}
\setmacro{tt_ns_sup_nu1e_4}{80}
\setmacro{e_ns_solar_nu1e_4}{3.24}
\setmacro{tt_ns_solar_nu1e_4_b64l8}{56}

%% file: gen/arxiv_table_solar_main.tex
\begin{table*}[t]\centering\small
\caption{Baseline training, SOL and SOLAR (with and without the start buffer) on seven one-dimensional PDEs at $N=16$ and $N=64$: relative $L_2$ error (\%) of the full trajectory over the 20 test fields (mean$\pm$std over the fields; bold: lowest mean of the row; SOL at $N=64$: mean and std averaged over two pool seeds) and training time in minutes, with one job on the GPU (SOL: estimated from a $1000$-iteration run of the same recipe, extrapolated to the full budget and corrected for the start-up overhead measured on the SOLAR run of the same pair; dataset generation, under two seconds at $N=16$, excluded). SOLAR's solver evaluations are one quarter of SOL's at equal iteration budgets. $^{\ast}$~fields with a non-finite rollout or reference excluded (two of twenty). $^{\dagger}$~Cahn--Hilliard: SOL and the baseline stay at the identity-predictor error ($92$--$93\,\%$) with the same $20\,000$ iterations as SOLAR (SOL time measured, single pool seed at $N=64$); the reference solver is not time-converged for this equation (Section~\ref{sec:limits}).}\label{tab:solar-main}
\resizebox{\linewidth}{!}{%
\begin{tabular}{lccccccccc}
\toprule
 & & \multicolumn{4}{c}{relative $L_2$ error (\%)} & \multicolumn{4}{c}{training time (min)} \\
\cmidrule(lr){3-6}\cmidrule(lr){7-10}
Equation & $N$ & Baseline & SOL & SOLAR & SOLAR+buffer & Baseline & SOL & SOLAR & SOLAR+buffer \\
\midrule
\multicolumn{10}{l}{\emph{$N=16$ grid points}} \\
Burgers & 16 & 0.30$\pm$0.19 & 0.24$\pm$0.14 & 0.19$\pm$0.08 & \textbf{0.16$\pm$0.06} & 16.5 & 19.5 & 9.4 & 9.5 \\
Advection & 16 & \textbf{0.34$\pm$0.20} & 1.09$\pm$0.65 & 0.35$\pm$0.15 & 0.36$\pm$0.11 & 20.5 & 10.8 & 4.3 & 4.6 \\
Allen--Cahn & 16 & \textbf{0.56$\pm$1.42} & 0.71$\pm$1.81 & 0.83$\pm$1.98 & 0.91$\pm$2.00 & 15.2 & 18.3 & 8.7 & 9.2 \\
Fisher--KPP & 16 & 0.09$\pm$0.02 & 3.26$\pm$0.26 & 2.40$\pm$0.23 & \textbf{0.04$\pm$0.01} & 14.5 & 19.4 & 8.8 & 9.2 \\
KdV & 16 & 4.53$\pm$1.82 & \textbf{2.56$\pm$3.73} & 2.68$\pm$3.77 & 3.31$\pm$2.65 & 73.4 & 18.9 & 6.0 & 6.2 \\
Kuramoto--Sivashinsky & 16 & 2.22$\pm$0.73 & 1.83$\pm$1.77 & \textbf{1.72$\pm$1.73} & 3.07$\pm$1.89 & 72.1 & 20.9 & 9.2 & 9.5 \\
Cahn--Hilliard$^{\dagger}$ & 16 & 93.29$\pm$3.60 & 93.24$\pm$3.65 & \textbf{0.17$\pm$0.24} & 0.19$\pm$0.21 & 75.1 & 20.8 & 9.1 & 9.7 \\
\midrule
\multicolumn{10}{l}{\emph{$N=64$ grid points}} \\
Burgers & 64 & 0.26$\pm$0.27 & 0.30$\pm$0.14 & \textbf{0.15$\pm$0.06} & 0.25$\pm$0.20 & 14.7 & 21.0 & 15.2 & 15.6 \\
Advection & 64 & \textbf{0.27$\pm$0.18} & 1.15$\pm$0.75 & 0.47$\pm$0.18 & 0.59$\pm$0.46 & 18.3 & 10.2 & 7.5 & 7.6 \\
Allen--Cahn & 64 & \textbf{0.35$\pm$0.14} & 0.50$\pm$0.35 & 0.48$\pm$0.35 & 0.50$\pm$0.35 & 14.7 & 17.5 & 14.8 & 15.3 \\
Fisher--KPP & 64 & \textbf{0.24$\pm$0.02} & 2.25$\pm$0.26 & 1.28$\pm$0.15 & 0.34$\pm$0.03 & 14.7 & 28.8 & 18.3 & 18.3 \\
KdV & 64 & 16.64$\pm$30.34 & 2.40$\pm$3.15$^{\ast}$ & \textbf{2.26$\pm$3.10$^{\ast}$} & 3.89$\pm$2.66$^{\ast}$ & 75.8 & 18.7 & 9.6 & 9.9 \\
Kuramoto--Sivashinsky & 64 & 2.23$\pm$0.89 & 1.94$\pm$1.85 & 1.72$\pm$1.80 & \textbf{0.86$\pm$0.41} & 80.2 & 19.9 & 15.1 & 15.6 \\
Cahn--Hilliard$^{\dagger}$ & 64 & 91.74$\pm$4.45 & 91.72$\pm$4.46 & \textbf{0.19$\pm$0.07} & 0.27$\pm$0.13 & 76.5 & 21.8 & 15.1 & 15.7 \\
\bottomrule
\end{tabular}}
\end{table*}

%% file: gen/arxiv_table_2d.tex
\begin{table*}[t]\centering\small
\caption{Navier--Stokes on a $64\times64$ grid: relative $L_2$ error (\%) of the whole 20-step rollout over the 20 test vorticities (mean$\pm$std over the fields; bold: lowest mean of the row) and training time in minutes (single runs, final model; dataset generation of the baseline, under one minute, excluded). SOLAR labels $32$ states every $4$ iterations with the start buffer.}\label{tab:2d}
\begin{tabular}{lccccc}
\toprule
 & & \multicolumn{2}{c}{relative $L_2$ error (\%)} & \multicolumn{2}{c}{training time (min)} \\
\cmidrule(lr){3-4}\cmidrule(lr){5-6}
Equation & $\nu$ & Baseline & SOLAR & Baseline & SOLAR \\
\midrule
Navier--Stokes & $10^{-3}$ & 0.45$\pm$0.18 & \textbf{0.26$\pm$0.14} & 99.6 & 75.4 \\
Navier--Stokes & $10^{-4}$ & 4.97$\pm$1.14 & \textbf{3.24$\pm$0.97} & 99.9 & 109.9 \\
\bottomrule
\end{tabular}
\end{table*}